\documentclass[cameraready]{Interspeech}
\usepackage[table]{xcolor}
\usepackage{cite}
\usepackage{amsmath,amssymb,amsfonts}
\usepackage{algorithmic}
\usepackage{graphicx}
\usepackage{textcomp}
\usepackage{multicol, multirow, makecell, booktabs}
\usepackage{tabularx}
\usepackage{arydshln}
\usepackage{comment}

\title{Continuous Time Modeling for Video Moment Retrieval\\based on Multimodal Large Language Model}

\author[affiliation={1}]{Takehiro}{Imamura}
\author[affiliation={2}]{Tatsuya}{Komatsu}
\author[affiliation={2}]{Hokuto}{Munakata}
\author[affiliation={1}]{Tomoki}{Toda}

\address{
    $^1$ Nagoya University, Japan \\
    $^2$ LY Corporation, Japan
}

\email{imamura.takehiro@g.sp.m.is.nagoya-u.ac.jp, \{hokuto.munakata,komatsu.tatsuya\}@lycorp.co.jp, toda.tomoki.v6@f.mail.nagoya-u.ac.jp}


\begin{document}

\maketitle

\begin{abstract}
% We propose continuous time representation for video moment retrieval (VMR) with multimodal large language models (MLLMs), which localize temporal segments in a video that match a natural-language query. 
% Unlike prior MLLM-based VMR that outputs moments as discrete-token sequences, we replace the moment text with a special token indicating a timestamp. 
% When this token is generated, we extract its hidden state from the MLLM and use a dedicated numeric head to directly predict continuous start/end times. 
% This formulation avoids the limitations of discrete time representations in capturing numerical differences and enables training with moment losses on continuous time.
% Experimental evaluations on multiple benchmarks demonstrate consistent improvements over baselines. 
% We further analyze design choices for special-token representations and identify effective configurations for continuous-time prediction in MLLM-based VMR.
We propose a continuous time modeling framework for video moment retrieval (VMR) with multimodal large language models (MLLMs), which localize temporal segments corresponding to a natural-language query.
Unlike prior MLLM-based approaches that generate timestamps as discrete text tokens, we replace timestamp text with a special token and decode it through a dedicated Time Decoder to directly predict continuous time.
We further introduce a Time Encoder that maps continuous time to the MLLM representation space, enabling seamless integration of continuous time within autoregressive generation.
By the continuous time modeling, our method preserves numerical structure and allows explicit optimization with temporal regression losses.
Experiments on multiple benchmarks demonstrate consistent improvements over discrete-time baselines.
We also analyze alternative special-token designs and identify effective strategies for continuous-time prediction in MLLM-based VMR.
\end{abstract}

\setlength{\abovedisplayskip}{4pt}
\setlength{\belowdisplayskip}{4pt}
\setlength{\abovedisplayshortskip}{4pt}
\setlength{\belowdisplayshortskip}{4pt}

\section{Introduction}
Video moment retrieval (VMR)~\cite{2dp-2mrc, mr_didemo, mr_charades-sta, mr1, mr2, mr3} aims to localize temporal segments in a video that correspond to a natural-language query (e.g., ``When does the white dog start barking?''). 
As videos are information-rich and often lengthy, such capability is essential for efficiently extracting relevant content across diverse domains.

One common approach to VMR adopts a transformer-based architecture~\cite{qd-detr, cg-detr, tr-detr, mrhd1, mrhd2, sg-detr}. 
Specifically, frame-level video features and token-level query features are fused via cross-modal attention, and the fused representations are used to predict query-relevant temporal intervals.
While this design is computationally efficient, it only models video-text relevance at the frame or token level, which can limit performance in long and complex situations.
In contrast, MLLM-based VMR models~\cite{mr-blip, llava-mr, smart, time-r1, chat-vtg, llava-st, unicorn} reformulate VMR as a language modeling task, where moment timestamps are generated as part of output text.
Timestamps are tokenized into sequences of discrete time representations and trained with standard next-token prediction using cross-entropy loss.
By leveraging large-scale multimodal pre-training, these models inherit strong long-context comprehension and rich situational reasoning capabilities, leading to more accurate localization of query-relevant temporal segments.

However, discrete time representations fail to preserve the numeric structure of time, since they reduce continuous numerical differences to categorical token mismatches.
For instance, at the token-level, the difference between 1 and 0 is treated equivalently to that between 1 and 9, causing the models to consider ``19'' closer to ``11'' than to ``20''.
Consequently, regression-based metrics defined in the time domain, such as L1 distance or Intersection over Union (IoU), cannot be directly optimized during training.
To mitigate this limitation, Time-R1~\cite{time-r1} introduces reinforcement learning (RL), where the generated timestamps are interpreted in continuous time and evaluated using regression-based metrics, whose scores are treated as rewards to approximate true temporal errors.
However, errors in timestamp predictions are inherently defined over continuous time; applying them to discretized time representations requires an indirect optimization via RL.
If the timestamps could be predicted directly in a continuous time space, errors could be computed explicitly and optimized in a fully differentiable manner, enabling more principled and straightforward temporal modeling.

Recently, several methods have been proposed to enable LLMs to model numbers in a continuous manner.
Some approaches introduce auxiliary regression losses on number-related embeddings, encouraging token representations to preserve numerical proximity~\cite{regress}.
NumGPT~\cite{numgpt} decomposes a number into an exponent and a mantissa, and predicts the mantissa as a continuous value within a bounded range using a dedicated regression head.
Similarly, xVAL~\cite{xval} and CNM~\cite{cnm} replace numeric text tokens with special placeholders, whose final-layer hidden states are mapped to continuous numerical values through a dedicated numeric head, instead of generating numbers purely as text.
These advances in continuous number modeling suggest a natural direction for VMR, where timestamps could be modeled in the continuous time domain.

In this work, we propose continuous time representations for MLLM-based VMR, inspired from xVAL and CNM, enabling direct prediction of timestamps in continuous time.
Instead of representing timestamps as sequences of discrete tokens, the model outputs a special token \texttt{<m>} at positions corresponding to timestamps.
The hidden states of \texttt{<m>} are then mapped into the continuous time space through a dedicated Time Decoder.
This design allows timestamps to be estimated directly in continuous space, making it possible to compute temporal regression errors explicitly.
To incorporate continuous time values as inputs, we also introduce a Time Encoder that maps continuous-valued timestamps into the MLLM's discrete token space again.
This design makes continuous time information interpretable to the model while preserving the standard next-token prediction training paradigm.

\begin{figure*}[t]
    \vspace{-5mm}
    \centerline{
        \includegraphics[width=2\columnwidth]
        {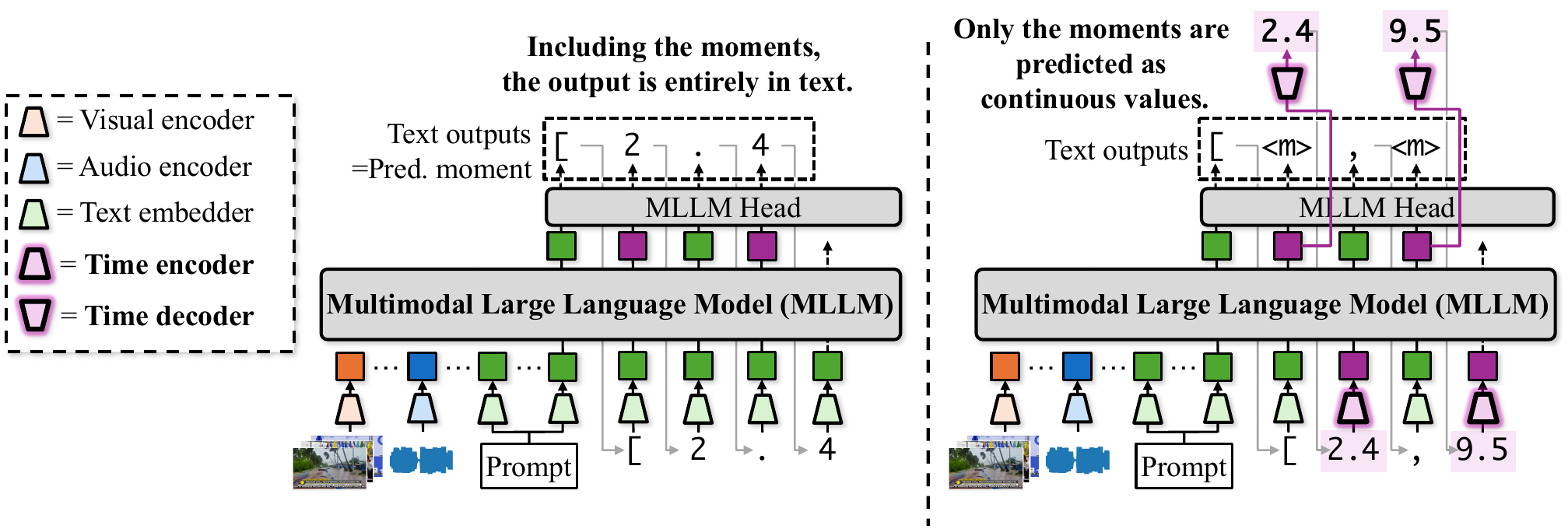}
        }
    %\centering
    %    \includegraphics[clip,  width=8cm]{figs/pseudo_song2.pdf}
    \vspace{-3mm}
    \caption{
    An overview of the proposed method. 
    Left: conventional MLLM-based VMR model with discrete time representations.
    Right: proposed model with continuous time representations.
    }
    \label{fig:overview}
    \vspace{-3mm}
\end{figure*}

\section{Conventional MLLM-based VMR model with discrete time representation}
\label{sec:proposed_mllm}
Given a video and a natural-language query (e.g., ``Where does the person open the door?''), an MLLM-based VMR model predicts the start and end timestamps of the corresponding moment in the video~\cite{mr-blip, llava-mr, smart}, as illustrated in the left part of Figure~\ref{fig:overview}.
The input comprises three modalities, video frames, audio, and text. 
Each modality is encoded by its backbone encoder, yielding visual patch embeddings $\mathbf{E}_v \in \mathbb{R}^{T_v \times d}$, audio token embeddings $\mathbf{E}_a \in \mathbb{R}^{T_a \times d}$, and text token embeddings $\mathbf{E}_q \in \mathbb{R}^{T_q \times d}$, where $T_v, T_a, T_q$ are the sequence length of each modality. 
These embeddings are concatenated and fed into the MLLM:
\begin{equation}
\mathbf{E}_{\text{input}} = [\mathbf{E}_v; \mathbf{E}_a; \mathbf{E}_q] \in \mathbb{R}^{(T_v + T_a + T_q) \times d}.
\end{equation}
The MLLM then autoregressively generates a sequence including discrete time representations $\mathbf{Y}=\{\hat{y}_1,\ldots,\hat{y}_T\}$ via next-token prediction:
\begin{equation}
p(\hat{y}_t \mid \hat{y}_{<t}, \mathbf{E}_{\text{input}})=\text{softmax}\left(g_{\text{lm}}(\mathbf{h}_t)\right),
\end{equation}
where $\mathbf{h}_t$ is the hidden state at position $t$ and $g_{\text{lm}}$ projects to the vocabulary. 
Supervised fine-tuning minimizes the cross-entropy loss
\begin{equation}
\label{eq:ce}
\mathcal{L}_{\text{CE}} = -\sum_{t=1}^{T} \log p(y_t \mid y_{<t}, \mathbf{E}_{\text{input}}),
\end{equation}
where $y_t$ is the ground-truth discrete time representation (e.g., ``[2.4, 9.5]'').

This formulation inherits an MLLM's long-context and complex-reasoning capabilities, but numerical distances in continuous time are not preserved, and temporal regression errors cannot be explicitly computed or directly optimized.

\section{Proposed continuous time representation method}

% discrete time representationでは扱えないモーメント間誤差を直接計算し学習に活かすため、本研究ではLLMの算術計算やSVG表現において提案されてきた数値の連続表現手法を、MLLM-based VMRに取り入れ、continuous time representationを実現する。
% continuous time representationにより、モーメント間誤差を直接計算することができ、モーメント損失を学習に利用できるようになる。
% To directly compute and leverage inter-moment errors that cannot be handled with discrete time representations, we incorporate into MLLM-based VMR a continuous numerical representation technique that has been proposed for arithmetic computation and SVG representations in LLMs~\cite{xval, cnm}, thereby enabling continuous time representations. 
% With continuous time representations, inter-moment errors can be computed directly, allowing the moment loss to be used for training.

To enable direct computation of temporal regression errors that cannot be optimized under discrete timestamp representations, we integrate continuous numerical modeling techniques from prior LLM research~\cite{xval, cnm} into MLLM-based VMR.
By representing timestamps in continuous time, temporal errors can be computed explicitly in the time domain, allowing a moment-level regression loss to be incorporated during training.
This formulation allows timestamp prediction to be treated as a continuous regression problem rather than a discrete generation task.

\subsection{Overview}

The right side of Figure~\ref{fig:overview} illustrates an overview of the proposed method.
During timestamp prediction, the proposed method generates special moment tokens (denoted as \texttt{<m>}) instead of representing timestamps as sequences of discrete tokens.
When a \texttt{<m>} token is generated, we extract the corresponding final layer hidden state from the MLLM and feed it into a Time Decoder, which maps it to a continuous time value.
Conversely, when timestamps are provided as input, a Time Encoder maps continuous time values into the embedding space.
Together, the Time Encoder and Time Decoder enable seamless integration of continuous time modeling into the autoregressive language modeling framework.

The output text becomes ``[\texttt{<m>}, \texttt{<m>}]'', where each \texttt{<m>} token corresponds to a continuous time value representing the start or end timestamp. 
By decoding \texttt{<m>} token by the Time Decoder, we obtain the final estimated interval, e.g., ``[2.4, 9.5]''.

\subsection{Time Encoder}
For continuous time modeling, the input embeddings should preserve numerical distance relationship between timestamps.
Following CNM~\cite{cnm}, we adopt Fourier feature mappings to embed scalar time values into a high-dimensional space.

Given timestamps in seconds, we first normalize it to $v \in [-1, 1]$ based on the maximum video duration. 
We then map $v$ to a $2k$-dimensional Fourier feature vector:
\begin{equation}
\gamma(v) = [\sin(2^0\pi v), \cos(2^0\pi v), \ldots, \sin(2^{k-1}\pi v), \cos(2^{k-1}\pi v)]
\end{equation}
where $\gamma(v) \in \mathbb{R}^{2k}$.

This resulting feature vector is projected into the MLLM embedding space via multi-layer perceptron (MLP) $f_{\text{time}}$:
\begin{equation}
\mathbf{e}_{\text{time}}(v) = f_{\text{time}}(\gamma(v)) \in \mathbb{R}^d.
\end{equation}
When timestamps are provided as inputs, the embedding $\mathbf{e}_{\text{time}}(v)$ replaces the standard token embedding of the special \texttt{<m>} token, enabling continuous time values to be processed within the autoregressive language modeling framework.

\subsection{Time Decoder}

For predicting continuous time representation, we employ a simple yet effective regression approach. 
At each position $i$ where the model generates a \texttt{<m>} token, we extract the corresponding hidden state $\mathbf{h}_{\text{last},i} \in \mathbb{R}^d$ from the MLLM's final layer. 
This hidden state is then fed into an MLP $g_{\text{time}}$, to produce a normalized continuous time representation:
\begin{equation}
\hat{v}_i = g_{\text{time}}(\mathbf{h}_{\text{last},i}).
\end{equation}

The normalized value $\hat{v}_i \in [-1, 1]$ is then de-normalized using the maximum duration $M$ (in seconds) to obtain the final continuous time representation:
\begin{equation}
\hat{t}_i = M \cdot \hat{v}_i.
\end{equation}
This formulation allows timestamp prediction to be treated as a differentiable regression problem within the autoregressive decoding process.
% Both the Time encoder $g_\phi$ and Time decoder $g_{\text{text}}$ are implemented as MLPs with multiple hidden layers, enabling them to learn complex mappings between numerical values and the MLLM's representation space.

\subsection{Loss function}
\label{sec:proposed_loss}

Our training objective combines two complementary loss terms: 
the standard cross-entropy loss for text tokens and a regression loss for continuous time representations, which cannot be directly optimized under discrete time representations.
For text generation, cross-entropy loss $\mathcal{L}_{\text{CE}}$~\eqref{eq:ce} is computed over the entire output sequence (including special token \texttt{<m>}) as described in Section~\ref{sec:proposed_mllm}.
For continuous time representation, we employ an L1 loss to encourage accurate localization, as commonly used in non-MLLM-based VMR models~\cite{qd-detr, cg-detr, tr-detr}.
Let $\mathcal{M} = \{i : y_i = \texttt{<m>}\}$ denote the set of positions where moment tokens appear, and let $t_i$ denote the ground truth continuous time value at position $i$. 
The L1 loss is computed as:
\begin{equation}
\mathcal{L}_{\text{L1}} = \frac{1}{|\mathcal{M}|} \sum_{i \in \mathcal{M}} |\hat{t}_i - t_i|.
\end{equation}
The final loss is a weighted combination of both terms:
\begin{equation}
\mathcal{L} = \mathcal{L}_{\text{CE}} + \lambda_{\text{L1}} \mathcal{L}_{\text{L1}}.
\end{equation}
where $\lambda_{\text{L1}}$ is a hyperparameter controlling the relative weight of the regression loss.

Additionally, we also consider incorporating the following Generalized Intersection over Union (GIoU) loss, which is commonly used in transformer-based VMR models~\cite{qd-detr, cg-detr, tr-detr}.
The GIoU loss is computed as:
\begin{equation}
\mathcal{L}_{\text{GIoU}} = 1 - \text{GIoU}([\hat{t}_{\text{start}}, \hat{t}_{\text{end}}], [t_{\text{start}}, t_{\text{end}}]).
\end{equation}
When $\mathcal{L}_{\text{GIoU}}$ is used, it is weighted by $\lambda_{\text{GIoU}}$ and added to the total loss.
Unlike RL-based approaches, our objective remains fully differentiable and can be optimized end-to-end via standard backpropagation.

\begin{figure}[t]
    % \vspace{-5mm}
    \centerline{
        \includegraphics[width=1\columnwidth]
        {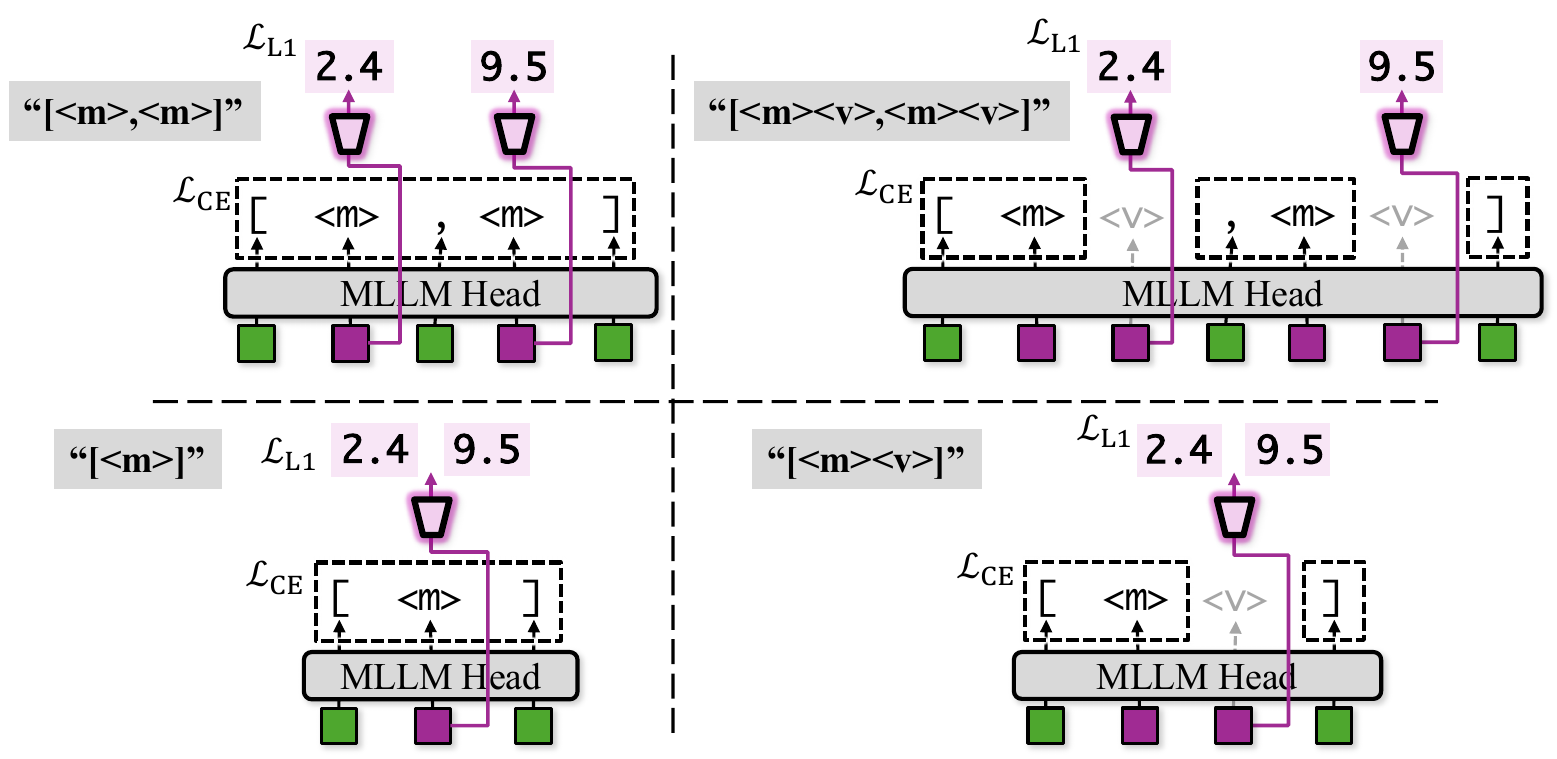}
        }
    %\centering
    %    \includegraphics[clip,  width=8cm]{figs/pseudo_song2.pdf}
    \vspace{-3mm}
    \caption{
    An overview of design variations.
    Only the part after the MLLM head in the right panel of Figure~\ref{fig:overview} is illustrated.
    }
    \label{fig:variation}
    \vspace{-5mm}
\end{figure}

\subsection{Strategies for Special Tokens and Time Decoding}
\label{sec:proposed_var}

Introducing continuous time regression into an autoregressive MLLM raises two design considerations:
(i) whether start and end timestamps should be predicted jointly by a single token or separately by two tokens, and
(ii) whether temporal regression should share the same hidden state used for token prediction or be read out from a dedicated auxiliary token.

Based on these design axes, we evaluate four variants shown in Figure~\ref{fig:variation}:

\textbf{[\texttt{<m>}, \texttt{<m>}]}:  
Separate start/end, regression from \texttt{<m>}.  
This formulation preserves autoregressive conditioning between start and end.

\textbf{[\texttt{<m>}]}:  
Joint start/end, regression from \texttt{<m>}.  
A compact representation reduces token usage, but requires a single hidden state to encode two temporal variables and language supervision.

\textbf{[\texttt{<m>}\texttt{<v>}, \texttt{<m>}\texttt{<v>}]}:  
Separate start/end, regression from \texttt{<v>}.  
Decoupling regression from \texttt{<m>} may reduce interference with language modeling; however, since \texttt{<v>} carries no semantic meaning and receives no cross-entropy supervision, its representation may be less stable.

\textbf{[\texttt{<m>}\texttt{<v>}]}:  
Joint start/end, regression from \texttt{<v>}.  
This variant combines compact interval representation with regression decoupling, while potentially limiting autoregressive dependency modeling.

\section{Experimental evaluation}

\begin{table*}[t]
    \centering
    \caption{Main results comparing different approaches for temporal moment prediction. All methods use both visual and audio features. 
    Continuous time representation uses L1 loss for temporal prediction.
    The moment style is described in Section~\ref{sec:proposed_var}.
    Text in \textcolor{lightgray}{gray} indicates visual-only inputs.
    }
    \vspace{-3mm}
    \label{tab:results_main}
    \scalebox{0.9}{
    \begin{tabular}{c:cc|ccc:ccc}

    \toprule

    &&
    &
    \multicolumn{3}{c:}{HiREST} &
    \multicolumn{3}{c}{Charades-STA}
    \\

    Backbone Model &
    Method &
    Moment style &
    &
    \multicolumn{2}{c:}{R1↑} &
    &
    \multicolumn{2}{c}{R1↑}
    \\

    &&
    &
    mIoU & @0.5 & @0.7 &
    mIoU & @0.5 & @0.7
    \\

    \midrule

    Qwen2.5-VL-7B &
    Time-R1~\cite{time-r1} &
    ``[2.4, 9.5]'' &
    $-$ &
    $-$ &
    $-$ &
    $-$ &
    $60.8$ &
    $35.3$
    \\

    \hdashline

    \multirow{3}{*}{\makecell[c]{Qwen2.5-Omni-7B}} &
    Zero-shot &
    $-$ &
    $47.79$ &
    $50.57$ &
    $24.43$ &
    $25.01$ &
    $25.08$ &
    $13.42$
    \\

    &
    \multirow{2}{*}{\makecell[c]{Supervised fine-tuning\\w/ discrete time representation}} &
    ``[2.4, 9.5]'' &
    $63.78$ &
    $76.70$ &
    $50.57$ &
    $58.34$ &
    $68.15$ &
    $46.29$
    \\

    &&
    \textcolor{lightgray}{``[2.4, 9.5]''} &
    \textcolor{lightgray}{$51.87$} &
    \textcolor{lightgray}{$56.82$} &
    \textcolor{lightgray}{$27.84$} &
    \textcolor{lightgray}{$57.80$} &
    \textcolor{lightgray}{$67.47$} &
    \textcolor{lightgray}{$44.22$}
    \\

    \hdashline

    \multirow{5}{*}{\makecell[c]{Qwen2.5-Omni-7B}} &
    \multirow{5}{*}{\makecell[c]{Supervised fine-tuning\\w/ continuous time representation\\(proposed method)}} &
    ``[\texttt{<m>}, \texttt{<m>}]'' &
    $\bf 66.70$ &
    $\bf 81.25$ &
    $50.00$ &
    $\bf 59.05$ &
    $\bf 70.70$ &
    $45.75$
    \\

    &&
    \textcolor{lightgray}{``[\texttt{<m>}, \texttt{<m>}]''} &
    \textcolor{lightgray}{$52.97$} &
    \textcolor{lightgray}{$62.50$} &
    \textcolor{lightgray}{$25.00$} &
    \textcolor{lightgray}{$58.29$} &
    \textcolor{lightgray}{$68.60$} &
    \textcolor{lightgray}{$45.24$}
    \\

    &&
    ``[\texttt{<m>}]'' &
    $64.07$ &
    $78.41$ &
    $46.02$ &
    $58.77$ &
    $69.84$ &
    $46.72$
    \\

    &&
    ``[\texttt{<m>}\texttt{<v>}, \texttt{<m>}\texttt{<v>}]'' &
    $64.27$ &
    $77.27$ &
    $50.00$ &
    $58.83$ &
    $70.30$ &
    $46.67$
    \\

    &&
    ``[\texttt{<m><v>}]'' &
    $64.83$ &
    $77.84$ &
    $\bf 52.27$ &
    $\bf 59.05$ &
    $70.08$ &
    $\bf 47.04$
    \\

    \bottomrule
    \end{tabular}
    }
    \vspace{-5mm}
\end{table*}

\subsection{Datasets}

We evaluate our method on two benchmark datasets for VMR:

\textbf{HiREST}~\cite{hirest} is a dataset designed for hierarchical video understanding tasks including VMR.
It primarily consists of speech-rich explanatory videos where the spoken content contains semantically important information. 
It provides 546 queries for training, 292 queries for validation, and 546 queries for testing.

\textbf{Charades-STA}~\cite{charades_sta} is constructed from the Charades dataset and focuses on everyday household activities in action-oriented videos.
It contains natural language queries paired with temporal annotations indicating relevant moments in videos depicting activities such as washing dishes, reading books, and other common actions.
It provides 9,848 videos and 16,128 annotations (12,408 for training and 3,720 for testing).

%Both datasets provide diverse scenarios for evaluating audio-visual moment retrieval, with HiREST emphasizing speech-rich content and Charades-STA focusing on action-oriented videos.

\subsection{Evaluation Metrics}

Following previous work~\cite{mr-blip, llava-mr, smart}, we report performance using mean Intersection over Union (mIoU) and Recall at rank 1 with IoU thresholds (R1@$\theta$).
R1@$\theta$ measures the top-1 retrieval accuracy, defined as the percentage of queries for which the predicted moment has an IoU with the ground truth moment exceeding threshold $\theta$. 
We report results at $\theta \in \{0.5, 0.7\}$. 
mIoU computes the average IoU between predicted and ground truth moments across all queries, providing a threshold-independent measure of localization quality.

\subsection{Experimental settings}

We used Qwen2.5-Omni-7B~\cite{qwen2.5-omni} as our backbone MLLM, which provides strong audio-visual understanding capabilities. 
Implementation was based on ms-swift framework~\cite{ms-swift}.
We used the following input prompt for the model: ``\texttt{Given the query `(\textit{VMR query})' and the video, output the moments (in seconds) where this happens.}''
We set the maximum duration $M = 1024$ and use Fourier feature dimension $k = 16$. Both $f_\text{time}$ and $g_\text{time}$ are implemented as 4-layer MLPs with hidden dimension 1024 and GeLU activations. 
The weight for L1 loss~$\lambda_{\text{L1}}$ was set to $0.01$, and when used, the GIoU loss weight~$\lambda_{\text{GIoU}}$ was set to $1$.
During training, we used AdamW~\cite{adamw} optimizer with learning rate $1 \times 10^{-4}$ and train for 3 epochs with batch size 1. 
For text generation during inference, we used greedy decoding.

\subsection{Main results}

Table~\ref{tab:results_main} presents the main results comparing our proposed continuous time representation approach with baseline methods. 
We compare against two baselines: (1) \textbf{Zero-Shot}, where the pre-trained MLLM is directly applied without fine-tuning, and (2) \textbf{discrete time representation}, where the model is fine-tuned with temporal boundaries represented as text strings.

% 結果より、提案手法はzero-shotおよびテキストベースのモーメント予測である従来のアプローチの性能を大きく上回っている。
% これより、モーメントをcontinuous time representationで表し、L1損失のようなinter-moment errorを学習に直接活用することの有効性が示される。
% さらに、Fine-Tuningを適用したモデルがzero-shotの性能を超えていることから、fine-tuningの有効性を再度確認できる。

The results demonstrate that our proposed method significantly outperforms both the zero-shot baseline and the conventional discrete time representation approach.
On HiREST, our continuous time representation achieves 66.70\% mIoU, substantially higher than discrete time representation (63.78\%).
On Charades-STA, our method achieves 59.05\% mIoU with particularly strong performance on R1@0.5 (70.70\%), indicating robust coarse-grained localization capabilities.
These improvements validate the effectiveness of representing moments with continuous time representations and directly leveraging inter-moment errors such as L1 loss during training.
Furthermore, the substantial performance gap between the fine-tuned models and the zero-shot baseline reconfirms the effectiveness of fine-tuning for VMR.

\subsection{Comparison of strategies for special token and time decoding}

Table~\ref{tab:results_main} compares strategies for special-token usage and continuous time decoding.
Overall, \texttt{[\texttt{<m>}, \texttt{<m>}]}
achieves the best mIoU and R1@0.5 on HiREST and the highest R1@0.5 on Charades-STA, while
\texttt{[\texttt{<m><v>}]}
yields the best R1@0.7 on both datasets, suggesting a trade-off between coarse overlap quality and stricter boundary accuracy.

Comparing time readout from \texttt{<m>}, the separate prediction
\texttt{[\texttt{<m>}, \texttt{<m>}]}
consistently outperforms the joint prediction
\texttt{[\texttt{<m>}]},
likely because the latter requires a single hidden state to support language modeling (cross-entropy) while regressing both start and end times (L1), which can create a representation bottleneck.
For \texttt{<v>}-based readout, the joint variant
\texttt{[\texttt{<m><v>}]}
outperforms
\texttt{[\texttt{<m><v>}, \texttt{<m><v>}]}.
Since \texttt{<v>} is not directly supervised by cross-entropy, inserting additional \texttt{<v>} tokens may destabilize generation. 
Using a single \texttt{<v>} readout can reduce such propagation while retaining the benefit of decoupling regression from the \texttt{<m>} token.

\section{Discussion}
\subsection{Comparison of loss functions}

\begin{table}[t]
    \centering
    \caption{Comparison of different loss functions. 
    The moment style is described in Section~\ref{sec:proposed_var}.
    }
    \label{tab:results_loss}
    \vspace{-3mm}
    \scalebox{0.76}{
    \begin{tabular}{c|ccc:ccc}

    \toprule

    &
    \multicolumn{3}{c:}{HiREST} &
    \multicolumn{3}{c}{Charades-STA}
    \\

    Loss &
    &
    \multicolumn{2}{c:}{R1↑} &
    &
    \multicolumn{2}{c}{R1↑}
    \\

    &
    mIoU & @0.5 & @0.7 &
    mIoU & @0.5 & @0.7
    \\

    \hline

    \rowcolor{lightgray!50} 
    & \multicolumn{3}{c}{Moment style: ``[\texttt{<m>}, \texttt{<m>}]''} &&& \\

    CE $+$ L1 &
    $\bf 66.70$ &
    $\bf 81.25$ &
    $50.00$ &
    $59.05$ &
    $70.70$ &
    $45.75$
    \\

    CE $+$ L1 $+$ GIoU &
    $63.53$ &
    $76.70$ &
    $44.32$ &
    $59.41$ &
    $70.08$ &
    $45.97$
    \\

    \hline
    
    \rowcolor{lightgray!50} 
    & \multicolumn{3}{c}{Moment style: ``[\texttt{<m>}]''} &&& \\

    CE $+$ L1 &
    $64.07$ &
    $78.41$ &
    $46.02$ &
    $58.77$ &
    $69.84$ &
    $\bf 46.72$
    \\

    CE $+$ L1 $+$ GIoU &
    $66.25$ &
    $79.55$ &
    $\bf 52.84$ &
    $\bf 60.11$ &
    $\bf 70.91$ &
    $46.05$
    \\

    \bottomrule
    \end{tabular}
    }
    \vspace{-5mm}
\end{table}

% 表~\ref{tab:results_loss}にモーメントに関する損失関数の比較結果を示す。
% 結果より、``[<m>, <m>]''においてはGIoU損失は大きな性能向上につながっていない、HiRESTに至っては性能の低下が起きている。
% これは、``[<m>, <m>]''では終点が視点を見て推定されているが、始点は終点を見て推定されていないというギャップが関係していると考えられる。
% GIoU損失はモーメント単位での正解区間との整合性を見るため、始点と終点を等価に扱えることが望ましいがそうなっていないことが原因であると考えられる。
% 対して、``[<m>]''においては、GIoU損失は一貫した性能向上を起こしている。
% これは、``[<m>]''では始点と終点を同時に一つのLLM last hidden stateから推定しており、二つを等価に扱っているからであると考えられる。

% Table~\ref{tab:results_loss} presents comparison results of loss functions for moments.
% The results show that for ``[\texttt{<m>}, \texttt{<m>}]'', the GIoU loss does not lead to significant performance improvements, and in the case of HiREST, it even causes significant performance degradation.
% This may be related to the fact that, in ``[\texttt{<m>}, \texttt{<m>}]'', the start and end times are not predicted simultaneously.
% Since the GIoU loss evaluates the predicted continuous time representations at the moment level, it is desirable to treat the start and end times equivalently.
% In contrast, for ``[\texttt{<m>}]'', the GIoU loss consistently leads to performance improvements.
% This is because in ``[\texttt{<m>}]'', both the start and end times are estimated simultaneously from a single MLLM's final-layer hidden state, treating the two equivalently.

Table~\ref{tab:results_loss} compares loss functions for moment prediction. 
The results show that for ``[\texttt{<m>}, \texttt{<m>}]'', the GIoU loss does not lead to significant performance improvements, and in the case of HiREST, it even causes performance degradation.
% This is possibly related to the fact that, in ``[\texttt{<m>}, \texttt{<m>}]'', the start and end times are not estimated jointly. 
% Since the GIoU loss evaluates continuous time representations at the moment level, it is preferable to optimize the start and end boundaries symmetrically. 
% GIoUは始点と終点どちらも用いて計算するため、GIoUによる最適化には始点と終点の相互作用を考慮する必要がある。
% にも関わらず``[\texttt{<m>}, \texttt{<m>}]''ではそれらを別々に出力するため、性能向上につながらなかったと考えられる。
GIoU uses both the start and end time representations to compute the loss. 
Therefore, optimizing with GIoU works best when the model considers how these two boundaries relate to each other. 
However, in ``[\texttt{<m>}, \texttt{<m>}]'', the model predicts the start and end time representations separately, which likely weakens this interaction and results in little or no performance improvement.
In contrast, for ``[\texttt{<m>}]'', the GIoU loss consistently improves performance. 
This is likely because ``[\texttt{<m>}]'' predicts both the start and end times simultaneously from a single MLLM's final-layer hidden state, thereby enabling optimization that captures the interaction between the start and end time representations.

\subsection{Effect of audio modality}

% 表~\ref{tab:results}に音声特徴量の有無による性能の比較結果を示す。
% 結果より全データセットで一貫して音声ありの性能が高いことがわかり、音声の有効性が示唆される。
% 加えて、Charades-STAよりHiRESTの方が音声の有無による性能のギャップが大きいことがわかる。
% これはQwen2.5-Omni-7Bモデルのaudio encoderにはWhisperが採用されていることが関係していると考えられる。
% HiRESTはspeech-centricなデータセットであるため、音声特徴量であるWhisperがよく効いたのだと考えられる。

Table~\ref{tab:results_main} partly presents comparison results of performance with and without audio features.
The results show that performance with audio is consistently higher across all datasets, suggesting the effectiveness of audio features.
Additionally, we observe that HiREST shows a larger performance gap with and without audio (25.92\% in mIoU) than Charades-STA (1.30\% in mIoU).
This is considered to be related to the fact that the Qwen2.5-Omni-7B model employs the encoder of Whisper as its audio encoder.
Since HiREST is a speech-centric dataset, the Whisper audio features are considered to be particularly effective.

\section{Conclusion}

We presented continuous time representation for MLLM-based VMR that overcomes the limitations of text-based temporal localization.
By replacing discrete time representation with special moment tokens and using dedicated Time Encoder/Decoder, our method enables MLLMs to model temporal boundaries as continuous values.
This formulation allows training with numerically meaningful regression objectives, resulting in more accurate temporal localization.
Experimental evaluations on multiple datasets show consistent gains over discrete time representation-based baselines, and additional analyses clarify effective design choices for moment-token representation and decoding.
% In future work, we plan to extend this continuous-time formulation to other temporal understanding tasks.

% \section{Acknowledgements}
% This work was supported in part by JST CREST Grant Number JPMJCR22D1, Japan.

\bibliographystyle{IEEEtran}
\bibliography{mybib}

\end{document}